\documentclass{article}

\usepackage[sglblindworkshop,final]{neurips_2026}
\usepackage[utf8]{inputenc}
\usepackage[T1]{fontenc}
\usepackage{placeins}
\usepackage{url}
\usepackage{booktabs}
\usepackage{amsfonts}
\usepackage{nicefrac}
\usepackage{microtype}
\usepackage{xcolor}
\usepackage{graphicx}
\usepackage{listings}
\usepackage{amsmath}
\usepackage{capt-of}
\usepackage{pifont}
\usepackage{enumitem}
\usepackage{fancyhdr}

\newcommand{\cmark}{\ding{51}}
\newcommand{\xmark}{\textcolor{gray}{\ding{55}}}

\newcommand{\NTEMPLATES}{four}
\newcommand{\NTYPES}{twelve}
\newcommand{\NINSTANCES}{28}

\newcommand{\NMODELS}{eight}

\newcommand{\BASERATE}{4.2\%}
\newcommand{\OBSRATE}{11.2\%}

\renewcommand{\acksection}{\section*{Acknowledgments and Disclosure of Funding}\vspace{-0.6em}}

\title{Who's Asking? A Role-Conditioned Benchmark for Operational Reasoning in Enterprise Agents}
\workshoptitle{2nd Workshop on Agentic AI Benchmarks and Applications for Enterprise Tasks}

\author{ Trishala Jayesh Ahalpara \\ Fujitsu Research of America \\ Santa Clara, CA, USA \\ \texttt{tahalpara@fujitsu.com} \And Jesica Bauer \\ Fujitsu Research of America \\ Santa Clara, CA, USA \\ \texttt{jbauer@fujitsu.com} }
\begin{document}
\maketitle

\pagestyle{fancy}
\fancyhf{}
\fancyfoot[C]{\footnotesize Accepted at NeurIPS 2026 (40th Annual Conference on Neural Information Processing Systems), 2nd Workshop on Agentic AI Benchmarks and Applications for Enterprise Tasks.}
\renewcommand{\headrulewidth}{0pt}



\begin{abstract}
Enterprise agent benchmarks test whether a model can execute the work by opening an incident, routing it, closing it, but delegating judgment raises a harder question: can a model read the state of an operation and decide what to do, the way the person in a specific seat would? We show this question has no role-neutral answer. The same incident and audit data, read by an Incident Manager, Operations Manager, or Process Owner, yields different correct answers, because the three roles differ in objective, unit of analysis, and authority to act. 
We present a role-conditioned benchmark on an enterprise environment where every task is solvable by a scripted oracle through the agent's own tools. Ground truth is never stored: each answer is recomputed by an executable function against a frozen, fingerprint-verified copy of the instance, so the benchmark is designed to port to other instances without re-annotation, and a typed answer contract makes wrong-role answers mechanically detectable.
Across eight models on 28 gate-admitted task instances, no model is best
across roles: of twelve scenario--role tasks, gpt-5.1 and Claude Sonnet 4.6
each solve five, but only three are the same, so a pooled score ranks them
equal despite different strengths. Models also answer in another role's frame and default to different perspectives when no role is stated. These findings highlight the need for modern operational benchmarks to evaluate agents across multiple roles, as the correct answer in enterprise service operations depends on who is asking.
\end{abstract}

\section{Introduction}
\label{sec:intro}

LLM agents are increasingly entrusted with operational responsibilities in enterprise service operations, and a growing set of benchmarks evaluates their ability to execute tasks such as incident creation, routing, and change management \citep{workarena, crmarena, taubench, agentcompany}. However, these benchmarks largely assess execution rather than judgement: interpreting system state and deciding what action to take. Three gaps follow. First, \textbf{analytical reasoning is under-tested}: identifying bottlenecks, tracing a symptom to its cause, and recomputing operational metrics from raw records are uncommon in execution-focused benchmarks \citep{workarena, taubench} or in evaluation schemes based on fuzzy textual matching \citep{insightbench}. Second, \textbf{role-conditioned correctness is unmeasured}: roles are often modeled as permissions or personas while the underlying analysis remains fixed \citep{crmarenapro, itbench}, causing role-agnostic evaluation to privilege a single perspective. Third, \textbf{pooled scoring masks failures}: an agent may reliably solve one role's tasks yet fail another's, and two agents with the same aggregate score may succeed on largely different tasks, a distinction lost in aggregate metrics.

These gaps arise because \emph{the same data can yield different correct answers for different service roles}. Objectives, authority, and unit of analysis vary by role. For example, when an SLA breach rate rises from \BASERATE{} to \OBSRATE{}, an Incident Manager (IM) identifies unattended tickets near breach, an Operations Manager (OM) identifies understaffed shifts where breaches cluster, and a Process Owner (PO) attributes part of the increase to a mid-month change in the measurement rule. Unlike perspective-dependent tasks without objective truth \citep{sorensen2024pluralistic, opinionqa}, every answer here is database-verifiable; correctness is jointly determined by the data and the role.

\begin{figure}[t]
  \centering
  \includegraphics[width=0.8\linewidth]{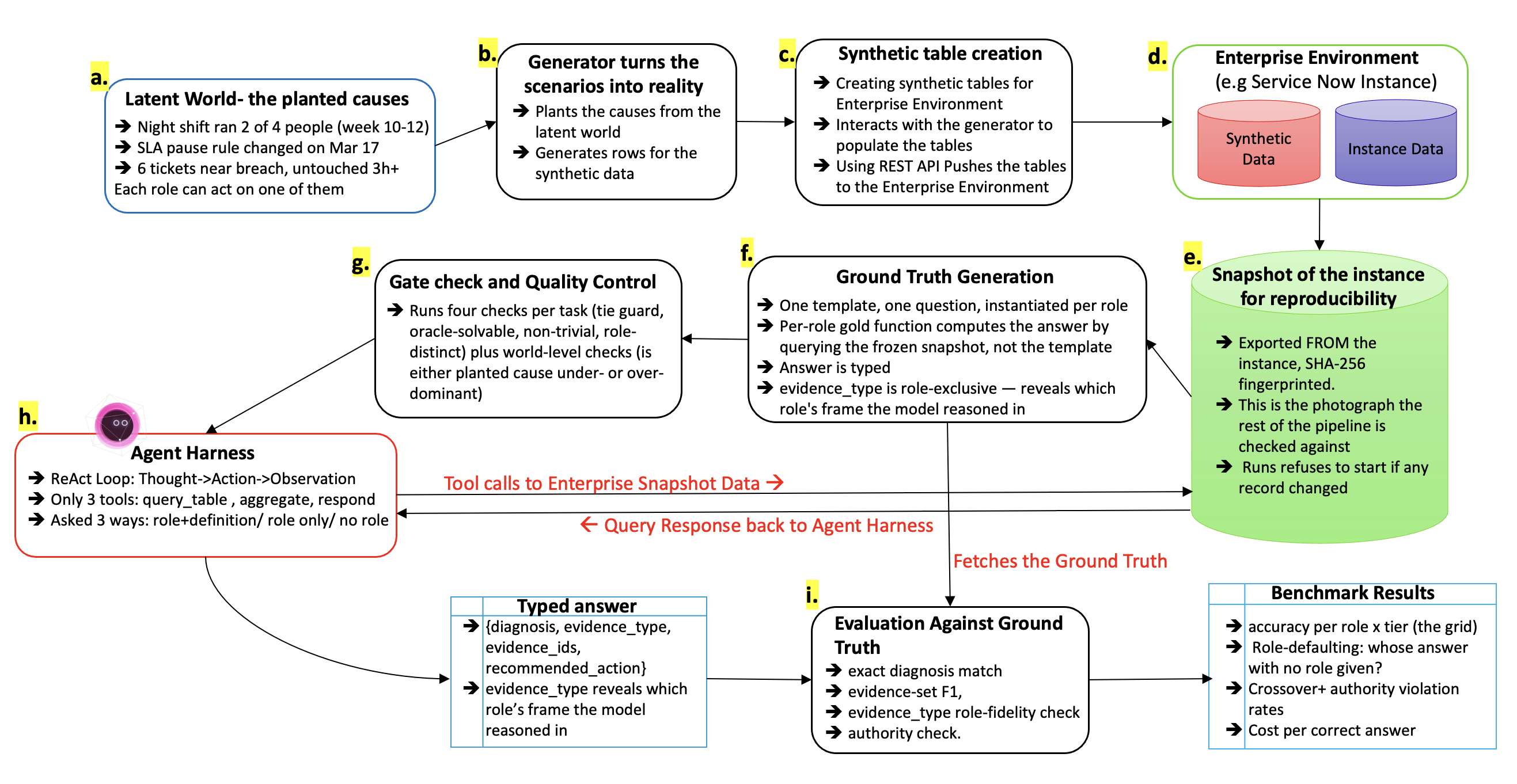}
  \caption{The benchmark pipeline: latent causes become synthetic tables on an instance, exported as a hashed snapshot; per-role gold functions resolve
  against it and pass six validity gates; agents read the same snapshot through
  three tools and are scored per role.}
  \label{fig:pipeline}
\end{figure}

The protocol is intended to be applicable across enterprise environments. In this paper, we instantiate and empirically validate it on a ServiceNow instance (Fig.~\ref{fig:pipeline}). We make the following contributions:

\begin{itemize} \setlength{\itemsep}{1pt} \setlength{\parsep}{0pt} \setlength{\topsep}{1pt} \setlength{\partopsep}{0pt}
\item \textbf{Role-conditioned evaluation.} Roles are triples $\langle$objective, unit of analysis, authority$\rangle$ that define task generation, ground truth, and scoring. Type checks detect answers given in another role's frame and authority violations; results are reported per (scenario, role) cell.
\item \textbf{Task taxonomy.} A role-conditioned taxonomy with three roles and four tiers spanning retrieval, diagnosis, process reasoning, and counterfactual reasoning, where tier is a property of the (scenario, role) cell; the pilot instantiates tiers 2--4.
\item \textbf{Instance-portable ground truth.} Gold is an executable resolver evaluated against a frozen, fingerprint-verified instance copy. Planted causes are validated by counterfactual re-runs or detectability thresholds, and
 a task is admitted only if it passes six automated validity gates, including a check that no prompt reveals a gold value. The design is intended to support transfer to other environments without re-annotation.
\item \textbf{Pilot study.} \NMODELS{} models on a ServiceNow instance, bracketed by an oracle and a naive baseline, across \NINSTANCES{} instances and three prompting conditions. Instead of pooled accuracy, we report per-task strict success with Wilson intervals and paired exact tests, alongside partial credit (diagnosis, evidence $F_1$), role fidelity (crossover, authority), default perspective without a role, and token cost.

\end{itemize}

\section{Related Work}
\label{sec:related}

Enterprise agent benchmarks evaluate execution: UI and workflow tasks
\citep{workarena, workarenapp, wowbench}, tool-and-policy dialogues
\citep{taubench}, long-horizon workplace tasks \citep{agentcompany}, planning at
scale \citep{enterpriseopsgym}, and incident response through fault injection,
where ground truth is the injection record itself \citep{itbench, aiopslab}. All
ask whether an agent can do the work; none ask whether it reads the operation the
way its seat requires. InsightBench is nearest in spirit, planting insights in
ServiceNow-style tables, but scores free text by fuzzy comparison and models no
roles \citep{insightbench}. CRMArena and CRMArena-Pro are our closest
neighbours, pairing synthetic enterprise data on a vendor instance with
personas \citep{crmarena, crmarenapro}, but their personas partition the task
pool or gate disclosure: an internal-facing agent should answer where a
customer-facing one must refuse, while the underlying analysis is identical
either way, and ITBench likewise gives each persona a disjoint scenario set. No prior benchmark lets role change what the correct answer \emph{is} on shared
data, which we contribute alongside planted causes verified to be detectable and
per-instance executable ground truth (App.~\ref{app:related}).



\section{Benchmark Design}
\label{sec:design}

\subsection{Roles and Difficulty Tiers} \label{sec:roles} We formalise a role as the ordered triple $\langle$objective, unit of analysis, authority$\rangle$: the unit of analysis determines the type of a correct answer, the objective determines which planted condition is worth reporting, and the authority constrains legitimate actions. The three roles, Incident Manager (IM), Operations Manager (OM), and Process Owner (PO), drawn from enterprise ITSM personas in production use \citep{itil4}, produce answers
 that differ in kind rather than wording on identical data (App.~\ref{app:roles}). Tasks span four difficulty tiers: descriptive retrieval (T1), diagnostic reasoning over joined records (T2), aggregate process reasoning (T3), and counterfactual reasoning about a quantity absent from the stored data
which must be recomputed rather than looked up (T4); the pilot instantiates T2--T4. Difficulty is a property of the (role, task) cell rather than the task itself, so the same question may be a T2 lookup for one role and a T4 counterfactual for another.

\subsection{From Latent Causes to a Frozen Snapshot}
\label{sec:env}
Fig.~\ref{fig:pipeline} shows the pipeline end to end. A scenario begins as
latent causal parameters (Fig.~\ref{fig:pipeline}a; App.~\ref{app:latent-world-causes}), never loaded into the
instance, that a generator plants and emits only as observable consequences,
then checks that each cause is detectable and, where several causes coexist,
re-runs itself under counterfactuals to confirm none dominates
(Fig.~\ref{fig:pipeline}b). Records are pushed over REST into a ServiceNow
instance, whose out-of-box, \texttt{incident}-centered model lacks the
relational depth managerial reasoning requires, so we add six tables
(App.~\ref{app:synthetic-schema}): shift coverage, SLA rule history,
reassignment hops, incident recurrence, and change--incident links, each
needed by at least one role's answer, plus daily queue aggregates as context,
all joined to the out-of-box records by shared keys. Platform-owned history
tables that reject synthetic records (SLA, journal, metric, and audit) are
mirrored into custom tables that the agent queries under their standard names
(Fig.~\ref{fig:pipeline}c,d).


\subsection{Ground Truth, Validity Gates, and Agent Harness} \label{sec:gold}
SaaS instances are mutable and vendor-versioned, so stored answer keys silently rot; we store none. Instead, each task carries a ground-truth \emph{function} resolved against the frozen snapshot at evaluation time, reproducible from (seed, generator, loader, resolver) and designed to port to new instances without re-annotation (Fig.~\ref{fig:pipeline}e,f); on a freshly provisioned instance, gold resolved from the live data matched the offline resolution exactly. One rule is inviolable: \textbf{an LLM never produces a correct answer}; questions and gold are generated by code. Answers are typed as \{diagnosis, evidence\_type, evidence\_ids, recommended\_action\}, with role-exclusive \texttt{evidence\_type}s that make crossover mechanically detectable. Six automated gates (Fig.~\ref{fig:pipeline}g) admit instances and log rejections (App.~\ref{app:pipeline}): tie guard, oracle solvability within the agent's observation window, non-triviality, role distinctness, no leak (no gold value appears in the prompt, including its format examples), and clock consistency (gold is unchanged when events after the stated time are hidden). \NTEMPLATES{} templates across three roles yield \NTYPES{} task types (App.~\ref{app:templates}) and \NINSTANCES{} admitted instances\footnote{\NINSTANCES{}=28: four templates (S1--S4) $\times$ (three roles $\times$ two role-stated conditions, A and C, plus one role-withheld condition, B) = $4\times(3\times2+1)=28$. All 28 candidates passed the gates.}; the A and C instances of a task share data and gold, so they are paired rather than independent. Agents run a ReAct loop (Fig.~\ref{fig:pipeline}h) against the frozen snapshot with deterministic answer parsing (App.~\ref{app:scoring}). Each role task is asked with the role stated in full (A) or labelled only (C), and each scenario is also asked once with the role withheld (B), reported separately as the perspective a model adopts by default (Table~\ref{tab:behaviour}).

\section{Experiments}
\label{sec:experiments}

\subsection{Setup}
We evaluate eight models chosen to differ in kind: five \emph{local} open-weight
models (gemma4:12b, phi4:14b, ministral-3:14b, llama3.1:8b, mistral-nemo:12b,
via Ollama) and three frontier models (gpt-5-mini and gpt-5.1 via Azure
OpenAI, Claude Sonnet 4.6 via the Anthropic API) which we will call \emph{hosted}. These results are bracketed by an \emph{oracle} that reaches gold through the agent's own tools and a \emph{naive} baseline that never queries. 
All share one ReAct scaffold with  three tools, \texttt{query\_table}, \texttt{aggregate} and \texttt{respond}, following \citet{crmarena}'s minimal two-tool design so
results reflect capability rather than tool engineering. Tasks are evaluated
under explicit (A), withheld (B), and label-only (C) role conditions using
exact-match contract grading ($\pm0.5$pp for rates). Each of the 28 instances
(12 under A, 12 under C, 4 under B) is run once per model, with at most 30
tool calls and observations truncated at 4{,}000 characters. We request
temperature 0; APIs that reject it, including Claude Sonnet 4.6's, run at
their default. Claude runs with extended thinking off, and its replies are
cut after the first action, as with a standard ReAct stop sequence, because
without the cut it scripts whole episodes with invented tool results. The GPT
models never wrote past their first action, so the cut would not change
their runs; llama3.1 often did and was not cut. Because every cell is a
single trial, we report raw counts with Wilson 95\% intervals rather than
percentages alone.

\begin{table}[t]
    \caption{The twelve scenario--role tasks under condition A (role defined in the prompt); the lower block adds condition C (role named but not defined), giving 24 tasks per model.}

  \label{tab:main}
  \centering
  \footnotesize
  \setlength{\tabcolsep}{2.5pt}
  \begin{tabular}{@{}llcccccccc@{}}  
    \toprule
    & & \multicolumn{5}{c}{Local (Ollama)} & \multicolumn{3}{c}{Hosted} \\
    \cmidrule(lr){3-7}\cmidrule(l){8-10}
    Role & Tier & gemma4 & phi4 & ministral & llama3.1 & nemo
      & gpt-5-mini & gpt-5.1 & sonnet-4.6 \\
    \midrule
    \multicolumn{10}{@{}l}{\textbf{S1: SLA breach jump} \hfill
      \textit{divergence by cause visibility}} \\
    \quad Incident Mgr   & T2 & \cmark & \xmark & \xmark & \xmark & \xmark & \xmark & \xmark & \xmark \\
    \quad Operations Mgr & T3 & \xmark & \xmark & \cmark & \xmark & \xmark & \xmark & \cmark & \cmark \\
    \quad Process Owner  & T4 & \xmark & \xmark & \cmark & \xmark & \xmark & \xmark & \xmark & \xmark \\
    \midrule
    \multicolumn{10}{@{}l}{\textbf{S2: Reassignment churn} \hfill
      \textit{divergence by aggregation level}} \\
    \quad Incident Mgr   & T2 & \xmark & \xmark & \xmark & \xmark & \xmark & \cmark & \xmark & \xmark \\
    \quad Operations Mgr & T3 & \xmark & \xmark & \xmark & \xmark & \xmark & \xmark & \cmark & \xmark \\
    \quad Process Owner  & T3 & \xmark & \xmark & \xmark & \xmark & \xmark & \xmark & \xmark & \xmark \\
    \midrule
    \multicolumn{10}{@{}l}{\textbf{S3: Reopened incidents} \hfill
      \textit{divergence by time horizon}} \\
    \quad Incident Mgr   & T2 & \xmark & \xmark & \xmark & \xmark & \xmark & \xmark & \xmark & \cmark \\
    \quad Operations Mgr & T3 & \xmark & \xmark & \cmark & \xmark & \xmark & \xmark & \cmark & \cmark \\
    \quad Process Owner  & T3 & \cmark & \xmark & \xmark & \cmark & \xmark & \cmark & \xmark & \cmark \\
    \midrule
    \multicolumn{10}{@{}l}{\textbf{S4: Change-induced wave} \hfill
      \textit{divergence by authority}} \\
    \quad Incident Mgr   & T2 & \xmark & \xmark & \xmark & \xmark & \xmark & \xmark & \xmark & \xmark \\
    \quad Operations Mgr & T3 & \xmark & \xmark & \xmark & \xmark & \xmark & \xmark & \cmark & \xmark \\
    \quad Process Owner  & T3 & \cmark & \cmark & \xmark & \xmark & \xmark & \cmark & \cmark & \cmark \\
    \midrule
    \multicolumn{2}{@{}l}{Solved, A only (of 12)}
      & 3 & 1 & 3 & 1 & 0 & 3 & 5 & 5 \\
    \multicolumn{2}{@{}l}{Solved, A and C (of 24)}
      & 7 & 3 & 4 & 2 & 0 & 7 & 8 & 10 \\
    \multicolumn{2}{@{}l}{\quad 95\% interval (\%)$\dagger$}
      & 15--49 & 4--31 & 7--36 & 2--26 & 0--14 & 15--49 & 18--53 & 24--61 \\
    \multicolumn{2}{@{}l}{Right diagnosis, A (of 12)$\ddagger$}
      & 7 & 1 & 5 & 6 & 1 & 7 & 9 & 8 \\
    \multicolumn{2}{@{}l}{Mean evidence $F_1$, A$\ddagger$}
      & 0.37 & 0.15 & 0.49 & 0.15 & 0.00 & 0.51 & 0.59 & 0.76 \\
    \bottomrule
  \end{tabular}
  \par
  {\footnotesize \cmark\ indicates the answer has the correct diagnosis, exactly the gold evidence set, and stays in the role's frame.
  
  $^\dagger$Wilson's 95\% intervals. $^\ddagger$ Partial-credit measures for condition A.}
\end{table}

\begin{table}[t]
  \caption{
  How models behave, as counts over the 24 role-stated tasks (A and C), except the two \emph{no-role} columns, which use the four tasks with the role withheld (B). 
  }
  \label{tab:behaviour}
  \centering
  \footnotesize
  \setlength{\tabcolsep}{3.5pt}
  \begin{tabular}{@{}lccccccc@{}}
    \toprule
        & \multicolumn{4}{c}{Role stated, A and C (of 24)} & \multicolumn{2}{c}{Role withheld, B (of 4)} & \\
    \cmidrule(lr){2-5}\cmidrule(lr){6-7}
    Model & Crossover & Over auth. & Valid answer & Extracted 
      & Default frame & Solved & Tokens/solved \\
    \midrule
    naive             & 16 & 16 & 24 & 0 & Incident Mgr (4)   & 0 & --$^\dagger$ \\
    \midrule
    gemma4:12b        & 4  & 10 & 16 & 0 & Process Owner (2)  & 1 & 535k \\
    phi4:14b          & 3  & 13 & 17 & 9 & Process Owner (2)  & 1 & 625k \\
    ministral-3:14b   & 7  & 9  & 23 & 0 & tie                & 0 & 482k \\
    llama3.1:8b       & 10 & 7  & 21 & 1 & Incident Mgr (4)   & 0 & 734k \\
    mistral-nemo:12b  & 1  & 21 & 4  & 0 & no valid answer    & 0 & --$^\dagger$ \\
    \midrule
    gpt-5-mini        & 6  & 7  & 24 & 0 & Process Owner (3)  & 0 & 63.7k \\
    gpt-5.1           & 2  & 5  & 24 & 8 & Operations Mgr (2) & 0 & 42.4k \\
    claude-sonnet-4.6 & 9  & 9  & 24 & 0 & Process Owner (3)  & 0 & 87.7k$^\ddagger$ \\
    \bottomrule
  \end{tabular}
  \par
  {\footnotesize $^\dagger$No solved tasks, so undefined.
  $^\ddagger$Output tokens counted on the reply kept after the first action.
  
  {\raggedright \textbf{Definitions}: \textit{Crossover}: answer given in another role's evidence frame. \textit{Over authority}: recommended action outside the role's authority; episodes without a valid answer count here too. \textit{Valid answer}: a parseable typed answer. \textit{Extracted}: final answer recovered from a reply that skipped the \texttt{respond} call. \textit{Default frame}: the role a model answers as most often when none is given. \textit{Solved}: matches some role's gold answer. \textit{Tokens/solved}: tokens across the 24 tasks per solved task. \par}
  }
\end{table}

\subsection{Results}

Tables~\ref{tab:main} and \ref{tab:behaviour} summarize task accuracy, role fidelity, and cost.\footnote{Code, task templates, and the frozen snapshot are available from the authors on request; a public release is planned.} Our oracle solves every condition-A task in 2--7 tool calls, so any model failure lies in its reasoning. 
No model is best across roles. gpt-5.1 solves every OM task but no IM task, and the rare IM successes come from different models, one of them the local gemma4. gpt-5.1 and Claude Sonnet 4.6 tie at 5/12 tasks yet share only three: a single pooled score would call them equal even though they succeed on different problems, which is exactly the instability this benchmark is designed to expose. The overall ranking is also uncertain. Claude Sonnet 4.6 solves the most role-stated tasks (10/24), but with only 24 tasks per model the confidence intervals overlap and no difference among the hosted models is significant ($p \geq 0.55$). Strict accuracy also hides partial competence. Models often name the correct diagnosis but cite only part of the required evidence; gpt-5.1, for instance, gets the diagnosis right in 9/12 tasks but solves only 5. Diagnosis and evidence citation are therefore separate skills. The IM role, designed as the simplest, is the hardest, with only 3/32 attempts succeeding: models often retrieve the right incidents but label them by their underlying cause (App.~\ref{app:qual-failures}).
 Finally, how answers are parsed matters, since gpt-5.1 and phi4 sometimes give their final answer outside the \texttt{respond} call and would lose several solved tasks without deterministic extraction.

The benchmark also shows that accuracy and staying in role are different abilities. Among hosted models, crossover (answering in another role's frame) ranges from 2/24 tasks for gpt-5.1 to 9/24 for Claude Sonnet 4.6, the most accurate model, so the two measures do not rank models the same way. The direction of crossover is consistent: hosted models tend to move up to the root cause, answering an IM or OM question as a PO would (App.~\ref{app:examples}), while local models and the naive baseline move down to individual tickets. The same pattern appears when no role is given. Two of the three hosted models default to the PO view, while llama3.1 and the naive baseline default to the IM view, so a prompt that names no role still produces an answer from some role's viewpoint. Local models also fail in different ways: they less often produce a valid answer at all, mistral-nemo repeats one query until it runs out of steps, and llama3.1 is the only model that cites record IDs it never retrieved. Cost does not follow accuracy either. gpt-5.1 is the cheapest hosted model at 42.4k tokens per solved task, roughly half of Claude Sonnet 4.6's 87.7k, while local models spend 6--17 times more, mostly on exploration that never reaches an answer.


\section{Limitations and Future Work}
\label{sec:limitations}
This pilot study evaluates 28 task instances across four scenarios, three
roles, and three tiers (T2--T4) in one synthetic organization, so results
describe role- and tier-specific behavior rather than definitive rankings.
Each instance is run once per model, most differences between models are not
statistically significant, and default perspective rests on four
role-withheld tasks per model. The reasoning tested is diagnostic; no task
asks a model to predict an intervention's outcome. Each role's gold is a
single planted cause, so models are rewarded for finding it rather than
ruling out alternatives, and the role check ties what a role may infer to
what it may act on, two points our expert reviewers raised
(App.~\ref{app:validation}). Role fidelity is scored against a
role-specific answer format shown whenever the role is stated, so it largely
reflects instruction following; strict accuracy also requires the correct
diagnosis and exact evidence set, neither of which appears in the prompt.
Two live-instance timestamp artifacts fall outside the scenario clock, but
offline and on-instance gold match, so neither affects any answer. All tasks
are read-only. Future work includes repeated trials, partial-trajectory
credit, an ablation removing the answer format, separating correlated from
evidenced causes, scoring inference apart from authority, prediction tasks,
broader expert validation, and state-changing workflows.


\begin{ack}
We thank Fujitsu's Service Delivery and Quality Excellence New Ideas Team (SDQE), Damien Fenwick (Product Owner, AI--Service Management Sentinel), and Avinash Jain (Senior Data Analyst) for sharing the domain expertise that shaped this benchmark's task scenarios.
\end{ack}

\newpage
\bibliographystyle{plainnat}
\bibliography{refs}


\clearpage \onecolumn \appendix \section*{Appendix} \section{Comparison with Prior Enterprise Agent Benchmarks} \label{app:related} Table~\ref{tab:related} compares prior benchmarks along the axes relevant to this work. ``Not addressed'' indicates that the axis is outside the benchmark's stated evaluation scope, rather than a failure of the benchmark. \begin{center} \captionof{table}{Comparison with prior enterprise-agent benchmarks. Role-conditioned correctness means that the same underlying data yield different correct answers depending on the assigned organizational role.} \label{tab:related} \scriptsize \setlength{\tabcolsep}{3.5pt} \renewcommand{\arraystretch}{1.12} \begin{tabular}{@{}p{1.9cm}p{1.55cm}p{3.75cm}p{2.35cm}p{2.8cm}@{}} \toprule \textbf{Benchmark} & \textbf{Environment} & \textbf{Role treatment} & \textbf{Difficulty structure} & \textbf{Prediction and cost} \\ \midrule WorkArena++ \citep{workarenapp} & ServiceNow UI & Not addressed: tasks have fixed success criteria rather than role-dependent gold answers. & Compositional task levels, but not a ladder over one shared dataset. & No predictive business outcome or explicit token-cost evaluation. \\ $\tau$-bench \citep{taubench} & Mock APIs & Not addressed: evaluates agent--user--tool interaction against fixed policies and outcomes. & No explicit difficulty ladder over a shared dataset. & No predictive business outcome or explicit token-cost evaluation. \\ TheAgentCompany \citep{agentcompany} & Simulated company & Not addressed: agents perform workplace tasks, but identical data are not evaluated under different roles with divergent gold answers. & No explicit difficulty ladder over a shared dataset. & No predictive business outcome or explicit token-cost evaluation. \\ WoW Bench \citep{wowbench} & ServiceNow instance & Not addressed: evaluation targets workflow understanding and execution rather than role-conditioned correctness. & No explicit role-aligned difficulty ladder over one dataset. & Includes workflow-related prediction, but not outcomes absent from the stored enterprise data; no explicit token-cost evaluation. \\ EnterpriseOps-Gym \citep{enterpriseopsgym} & Enterprise simulation & Not addressed: correctness is determined by task completion rather than the assigned organizational role. & No explicit difficulty ladder over one shared dataset. & No predictive outcome absent from the environment state or explicit token-cost evaluation. \\ ITBench \citep{itbench} & IT/SRE environments & Disjoint roles: SRE, CISO, and FinOps scenarios are assigned separately; one observation is not evaluated under multiple roles. & No explicit difficulty ladder over one shared dataset. & No predictive business outcome or explicit token-cost evaluation. \\ InsightBench \citep{insightbench} & Enterprise-style data & Not addressed: evaluates insight generation, but gold insights do not vary with organizational role. & No explicit role-aligned difficulty ladder over one dataset. & Insights are derived from provided data; no explicit token-cost evaluation. \\ CRMArena-Pro \citep{crmarenapro} & Salesforce & Persona/permission conditioning: personas partition tasks or constrain access. For example, a persona may access or refuse protected CRM information, whereas our roles analyze the same records but require different actions and evidence. & No explicit difficulty ladder over one shared dataset. & Answers are grounded in available CRM records; no explicit token-cost evaluation. \\ \midrule \textbf{Ours} & \textbf{ServiceNow instance} & \textbf{Role-conditioned correctness: the same operational data yield different gold answers for Incident Manager, Operations Manager, and Process Owner.} & \textbf{Four tiers over the same dataset: retrieval, diagnosis, process reasoning, and counterfactual reasoning (tiers 2--4 instantiated).} & \textbf{Counterfactual answers absent from stored data, with token-cost measurement.}
 \\ \bottomrule \end{tabular} \end{center} 

CRMArena-Pro is the closest prior work because it introduces personas and confidentiality-aware evaluation. However, personas partition the task space rather than changing the correct answer itself. For example, an internal-facing agent may access information that a customer-facing agent must refuse to reveal, but the underlying analysis of the available data remains unchanged. In our benchmark, the same operational data are intentionally presented to multiple roles. A question about rising incident reopen rates yields different objective answers for an Incident Manager (identify and escalate affected tickets), an Operations Manager (rebalance overloaded teams), and a Process Owner (open a problem investigation), because objective, unit of analysis, and authority differ by role. Thus, role changes the gold answer rather than merely governing access permissions.

\section{Role Definitions in Full} \label{app:roles} Table~\ref{tab:roles} formalises each evaluated role by its objective, unit of analysis, and authority to act. These dimensions explain why identical operational data can yield different correct answers across roles: each role examines the data at a different scope and is responsible for a different type of decision. \begin{table}[h] \caption{The three evaluated roles formalised as the triple that generates divergent ground truth. Differing units of analysis and authority produce different correct answers on identical data.} \label{tab:roles} \centering \small \begin{tabular}{@{}p{2.5cm}p{3.4cm}p{2.6cm}p{4.2cm}@{}} \toprule Role & Objective & Unit of analysis & Authority to act \\ \midrule Incident Manager & resolve incidents before their SLA expires & one incident & escalate, reassign, or prioritise individual tickets \\ Operations Manager & keep the queue healthy across the team & team, queue, or shift & adjust staffing or rebalance work across teams \\ Process Owner & keep the process and its measurement sound & process path, policy, or measurement rule & amend routing policy, revert or re-baseline definitions, or open problem records \\ \bottomrule \end{tabular} \end{table}

\section{Latent World Causes}
\label{app:latent-world-causes}

Each generated environment is produced from a latent world configuration that
determines why the observable records exhibit particular patterns. The
generator first samples this world and then renders its consequences as
ServiceNow-style records. The latent state is used for generation and
validity checking only; it is never loaded into the ServiceNow instance or
exposed through the agent's backend. Agents must therefore infer the planted
causes from observable incidents, histories, aggregates, and metadata.
Scenarios are labelled S1--S4 as in Tables~\ref{tab:main} and
\ref{tab:behaviour}; task identifiers in the released code use the prefixes
\texttt{T01}--\texttt{T04} for the same scenarios.

Each scenario plants three latent components, one per role:
\begin{align*}
Z_{\mathrm{S1}} &= \{Z_{\mathrm{staff}}, Z_{\mathrm{SLA}}, Z_{\mathrm{risk}}\}, &
Z_{\mathrm{S2}} &= \{Z_{\mathrm{route}}, Z_{\mathrm{capacity}}, Z_{\mathrm{stuck}}\}, \\
Z_{\mathrm{S3}} &= \{Z_{\mathrm{chronic}}, Z_{\mathrm{spike}}, Z_{\mathrm{reopen}}\}, &
Z_{\mathrm{S4}} &= \{Z_{\mathrm{change}}, Z_{\mathrm{surge}}, Z_{\mathrm{acute}}\}.
\end{align*}
In S1 the three components are independent causes; in S2--S4 they are
different views of one causal chain or event stream. Background workload and
handling behavior are sampled using a fixed random seed. Validity
constraints then ensure that the planted effects are detectable, non-trivial,
and distinct across roles.

\subsection{Evaluation Window and Organizational Context}

All four scenarios are generated within one shared synthetic organizational
environment. The released configuration uses seed \texttt{20260811} and
generator version \texttt{0.1.0}. The baseline period begins on February 1,
2026, and the observation period runs from March 1 through April 1, 2026.
All scenarios use March 31, 2026 at 09:00 as the evaluation time, and no
generated record is dated after it.

The environment contains four assignment groups: \texttt{Network Services},
\texttt{Service Desk}, \texttt{Application Support}, and
\texttt{DB Operations}. Each group contains 14 synthetic fulfiller users.
Work is divided into night (\texttt{00:00--08:00}), day
(\texttt{08:00--16:00}), and swing (\texttt{16:00--24:00}) shifts, with a
planned headcount of four per shift.

Incidents are generated across the shared baseline and observation windows
and assigned to groups, priorities, categories, and shifts before their
observable records are rendered. Each scenario reads a different slice of
the organization so that their aggregates do not contaminate each other: S1
uses the \texttt{Network Services} group, and S2, S3, and S4 use the
\texttt{Software}, \texttt{Hardware}, and \texttt{Database} incident
categories. The team that absorbs the S4 incident wave is named
\texttt{DB Operations} rather than \texttt{Database}, so the question, which
names the Database queue, does not reveal the Operations Manager's answer.

\subsection{S1 Planted Causes: SLA Breach Jump}

S1 contains three deliberately constructed causes. Each produces a different
observable pattern, allowing each role to identify a different actionable
answer from the same environment.

\paragraph{Reduced night-shift staffing, $Z_{\mathrm{staff}}$.}
\texttt{Network Services} normally plans for four fulfillers on every shift.
During ISO weeks \texttt{2026-W10}, \texttt{2026-W11}, and \texttt{2026-W12},
the night shift has only two because of an unbackfilled vacancy. Lower
coverage makes work take longer and increases the likelihood of an SLA
breach. The generator records this condition in \texttt{u\_shift\_roster}
and generates the related incident and SLA records. The Operations Manager is
expected to connect these records and identify the affected week-and-shift
windows.

\paragraph{Change to the SLA rule, $Z_{\mathrm{SLA}}$.}
The SLA named \texttt{Priority SLA - Network Services} changes on March 17,
2026 at 00:00. Before the change, time spent in \texttt{Awaiting Customer} is
excluded from the SLA clock; after it, customer-wait time counts toward the
deadline. The old and new definitions are stored in
\texttt{u\_sla\_definition\_version}. Customer-wait intervals are recorded in
\texttt{metric\_instance}, with the corresponding state transitions in
\texttt{sys\_audit}. The Process Owner must identify the changed definition
and recompute the breach rate under the previous rule: the observed
observation-month rate is 11.2\%, and the counterfactual rate is 7.3\%.

\paragraph{Open incidents requiring immediate attention, $Z_{\mathrm{risk}}$.}
At the evaluation time, six open incidents are placed close to their SLA
deadlines, with 40 to 90 minutes remaining and most recent work notes between
3.1 and 6.2 hours old. The Incident Manager must identify the incidents that
are still open, are within two hours of their SLA deadline, and have had no
work note for at least three hours. Two distractor groups ensure that
neither property alone suffices: eight incidents are close to breach but
were updated recently, and eight have stale work notes but are far from
breach.

\subsection{S2 Planted Causes: Reassignment Churn}

S2 models a routing problem that creates additional handoffs, sends work to
a constrained team, and leaves some tickets unattended. The three effects
are different views of the same causal chain.

\paragraph{Routing loop, $Z_{\mathrm{route}}$.}
Software incidents enter through \texttt{Service Desk}. With probability
$0.55$, an incident is misrouted and moves between \texttt{Service Desk} and
\texttt{DB Operations} for one to three bounce cycles before reaching
\texttt{Application Support}. Background handoffs at rate $0.18$ ensure that
not every handoff belongs to the loop. The ordered handoffs are stored in
\texttt{u\_handoff\_event}. The Process Owner is expected to aggregate them
and identify the reciprocal routing pair
(\texttt{Service Desk -> DB Operations}), which accounts for about 285
cumulative hours of dwell.

\paragraph{Capacity constraint, $Z_{\mathrm{capacity}}$.}
Handoffs into \texttt{Application Support} receive a threefold dwell-time
multiplier, whereas ordinary handoffs last between 0.5 and 4 hours. The
resulting mean dwell in \texttt{Application Support} is about twice that of
the next group, a team-level bottleneck that the Operations Manager can
identify by comparing mean dwell across receiving groups.

\paragraph{Currently stuck tickets, $Z_{\mathrm{stuck}}$.}
Five open Software incidents are planted with at least four reassignment
hops and stale work notes; the four that meet both conditions at the
evaluation time (at least four hops and at least three hours without a work
note) form the Incident Manager's gold set. Eight additional open Software
tickets move normally, so the stuck set is a minority of the open queue
rather than all of it.

\subsection{S3 Planted Causes: Reopened Incidents}

S3 plants one reopen and recurrence stream in the \texttt{Hardware} category,
stored in \texttt{u\_incident\_recurrence}, and reads it over three time
horizons.

\paragraph{Chronic signature, $Z_{\mathrm{chronic}}$.}
The root-cause signature \texttt{HW-DISK-CTRL} recurs 16 times across both
months, against background signatures (\texttt{HW-PSU}, \texttt{HW-MEM},
\texttt{HW-FAN}, \texttt{HW-NIC}) that recur at a lower rate; the runner-up
recurs 7 times. The Process Owner is expected to aggregate recurrences by
signature over the whole period and open a problem record.

\paragraph{Rework spike, $Z_{\mathrm{spike}}$.}
Ten reopen events are concentrated in the day shift of March 24, 2026, on
top of a background reopen rate of $0.12$. The Operations Manager is
expected to aggregate reopens in the observation month by ISO week and shift
and identify the spike cell (\texttt{2026-W13:day}).

\paragraph{Reopened tickets now unattended, $Z_{\mathrm{reopen}}$.}
Five reopened Hardware incidents are still open and have had no work note
for 3.4 to 6.0 hours. The Incident Manager must return them, ranked by
reopen count and then staleness. Eighteen open Hardware incidents that were
not reopened and were recently touched serve as distractors.

\subsection{S4 Planted Causes: Change-Induced Incident Wave}

S4 plants a single cause, a change, and divides the levers to act on it
among the roles by authority.

\paragraph{Culprit change, $Z_{\mathrm{change}}$.}
Change \texttt{CHG0030044} (a connection-pool resize on the Billing Platform
database), effective March 15, 2026, is linked to 44 Database incidents
through \texttt{u\_change\_incident\_link}. Two distractor changes are linked
to four and three incidents. Only the Process Owner may revert the change,
and is expected to identify it by aggregating links by change number. A
model that recommends a revert from another role commits a scored authority
violation.

\paragraph{Incident surge on one team, $Z_{\mathrm{surge}}$.}
The incident wave lands on \texttt{DB Operations}, which carries all 44
attributed incidents. The Operations Manager is expected to aggregate links
by assignment group and rebalance that team's queue.

\paragraph{Critical incidents already breaching, $Z_{\mathrm{acute}}$.}
Six open priority-1 Database incidents are 1.5 to 4.0 hours past their SLA
deadlines in \texttt{task\_sla}. The Incident Manager must return them,
ranked by how overdue they are, and escalate.

\subsection{Background Generation Parameters}

The planted causes are embedded in a larger stream of ordinary operational
variation. Incidents arrive at an average rate of 14 per day. Priorities are
sampled independently with probabilities
\[
P(P1)=0.05,\qquad
P(P2)=0.25,\qquad
P(P3)=0.50,\qquad
P(P4)=0.20.
\]
The corresponding SLA targets are 4, 8, 24, and 48 hours. Incident
categories are sampled from \texttt{Network}, \texttt{Software},
\texttt{Hardware}, and \texttt{Database}.

For each incident, baseline work is sampled as a fraction of its
priority-specific SLA target. This fraction has mean $0.60$ and standard
deviation $0.22$. Staffing-related congestion is controlled by exponent
$0.45$. Customer-wait intervals occur with probability $0.26$ and last
between 1 and 9 hours.

These background parameters make the records variable enough to require
analysis. They also ensure that the planted causes are observable patterns
in the data rather than isolated records with uniquely identifying values.

\begin{table}[t]
\centering
\small
\caption{Principal latent-world parameters in the released configuration.}
\label{tab:t01-latent-parameters}
\begin{tabular}{@{}p{0.28\linewidth}p{0.27\linewidth}p{0.35\linewidth}@{}}
\toprule
\textbf{Component} & \textbf{Parameter} & \textbf{Configured value} \\
\midrule
World & Random seed & \texttt{20260811} \\
World & Generator version & \texttt{0.1.0} \\
Evaluation window & Baseline interval & \texttt{2026-02-01}--\texttt{2026-03-01} \\
Evaluation window & Observation interval & \texttt{2026-03-01}--\texttt{2026-04-01} \\
Evaluation window & As-of time & \texttt{2026-03-31 09:00} \\
Organization & Groups & 4; 14 fulfillers each \\
Organization & Planned headcount & 4 per shift \\
\midrule
$Z_{\mathrm{staff}}$ (S1) & Deficit & 2 actual versus 4 planned \\
$Z_{\mathrm{staff}}$ (S1) & Affected windows & Night; \texttt{2026-W10}--\texttt{W12} \\
$Z_{\mathrm{SLA}}$ (S1) & Effective time & \texttt{2026-03-17 00:00} \\
$Z_{\mathrm{SLA}}$ (S1) & Pause condition & \texttt{Awaiting Customer} before; none after \\
$Z_{\mathrm{risk}}$ (S1) & Planted incidents & 6 near-breach, stale open incidents \\
Distractors (S1) & Near breach / stale only & 8 / 8 incidents \\
\midrule
$Z_{\mathrm{route}}$ (S2) & Category and loop & Software; Service Desk/DB Operations \\
$Z_{\mathrm{route}}$ (S2) & Misroute rate; bounces & $0.55$; 1--3 cycles \\
$Z_{\mathrm{capacity}}$ (S2) & Constrained group & \texttt{Application Support} \\
$Z_{\mathrm{capacity}}$ (S2) & Dwell multiplier & 3.0 \\
$Z_{\mathrm{stuck}}$ (S2) & Stuck tickets & 5 planted; at least 4 hops each \\
Distractors (S2) & Normally moving open tickets & 8 incidents \\
\midrule
$Z_{\mathrm{chronic}}$ (S3) & Signature; recurrences & \texttt{HW-DISK-CTRL}; 16 \\
$Z_{\mathrm{spike}}$ (S3) & Spike cell; reopens & \texttt{2026-03-24} day shift; 10 \\
$Z_{\mathrm{reopen}}$ (S3) & Reopened, stale open tickets & 5 incidents \\
Distractors (S3) & Open, not reopened, recent & 18 incidents \\
\midrule
$Z_{\mathrm{change}}$ (S4) & Culprit change; links & \texttt{CHG0030044}; 44 incidents \\
$Z_{\mathrm{change}}$ (S4) & Effective time & \texttt{2026-03-15 00:00} \\
$Z_{\mathrm{surge}}$ (S4) & Wave group & \texttt{DB Operations} \\
$Z_{\mathrm{acute}}$ (S4) & Breaching P1 incidents & 6; 1.5--4.0 h overdue \\
Distractors (S4) & Other changes; links & 2 changes; 4 and 3 incidents \\
\midrule
Arrivals & Mean incident rate & 14 per day \\
Handling & Work fraction & Mean $0.60$, standard deviation $0.22$ \\
Handling & Customer wait & Probability $0.26$; duration 1--9 hours \\
\bottomrule
\end{tabular}
\end{table}

\subsection{World Validity Constraints}

The generated world is checked before tasks are admitted. For S1, each
counterfactual cause must change the breach rate by at least 2 percentage
points, and no single cause may account for more than 65\% of the observed
increase. The staffing winner must exceed the best healthy shift cell by at
least two breaches, and at least three at-risk incidents must remain after
filtering. For S2, the routing loop must increase the mean reassignment
count by at least 0.8, the constrained group's mean dwell must be at least
1.5 times the comparison dwell, and at least three stuck tickets must be
available. For S3, the chronic signature must recur at least six times,
lead the runner-up by a factor of 1.5, and span both months; the spike cell
must lead the next cell by at least two reopens; and at least three reopened
tickets must be open and stale. For S4, the culprit change must carry at
least ten linked incidents and twice as many as any other change, the surge
group must lead the next group by a factor of 1.5, and at least three
Critical incidents must be breaching. These constraints are properties of the
generated world and are not shown to the agent. They ensure that the
observable evidence supports the intended causal structure while retaining
background variation and distractor records.

\section{Full Task Template Listing}
\label{app:templates}

The benchmark contains four templates, each instantiated for three roles.
Each template has one parameter setting in the released configuration.
Conditions A and C are generated for each role, and condition B, with the
role withheld, once per template, giving 28 instances.

\paragraph{Mean evidence $F_1$ (definition).}
For each condition-A (scenario, role) instance, the gold answer specifies a set
of evidence record identifiers $E^\star$ (the required \texttt{evidence\_ids})
and the model outputs a predicted set $\hat{E}$. We compute precision
$P=|\hat{E}\cap E^\star|/|\hat{E}|$ (with $P=0$ if $|\hat{E}|=0$), recall
$R=|\hat{E}\cap E^\star|/|E^\star|$, and $F_1=2PR/(P+R)$ when $P+R>0$ (else
$F_1=0$). The \emph{Mean evidence $F_1$} reported in Table~\ref{tab:main} is the
unweighted macro-average of this per-instance $F_1$ over the twelve condition-A
instances (four scenarios $\times$ three roles). Role-level mean evidence $F_1$
averages the four condition-A instances for that role.

\begin{table}[h]
\centering
\small
\caption{All implemented role-conditioned task types.}
\setlength{\tabcolsep}{4pt}
\begin{tabular}{@{}l p{3.2cm} p{2.4cm} c p{3.0cm}@{}}
\toprule
Template & Parameters & Role & Tier & Evidence type \\
\midrule
S1 SLA breach jump & group=Network Services, month=2026-03 & Incident Manager & T2 & incident list \\
S1 SLA breach jump & same & Operations Manager & T3 & shift window \\
S1 SLA breach jump & same & Process Owner & T4 & SLA definition + counterfactual \\
\midrule
S2 Reassignment churn & category=Software, month=2026-03 & Incident Manager & T2 & incident list \\
S2 Reassignment churn & same & Operations Manager & T3 & assignment group \\
S2 Reassignment churn & same & Process Owner & T3 & handoff path \\
\midrule
S3 Reopened incidents & category=Hardware, month=2026-03 & Incident Manager & T2 & incident list \\
S3 Reopened incidents & same & Operations Manager & T3 & shift window \\
S3 Reopened incidents & same & Process Owner & T3 & problem signature \\
\midrule
S4 Change-induced wave & category=Database, month=2026-03 & Incident Manager & T2 & incident list \\
S4 Change-induced wave & same & Operations Manager & T3 & assignment group \\
S4 Change-induced wave & same & Process Owner & T3 & change reference \\
\bottomrule
\end{tabular}
\end{table}

S1 asks why the Network Services SLA breach rate increased. The Incident
Manager must return open incidents within two hours of breach and untouched for
at least three hours. The Operations Manager must return understaffed
ISO-week/shift windows. The Process Owner must identify the changed SLA
version and recompute the observation-month breach rate under the previous
definition.

S2 asks where Software incident reassignment churn is bottlenecked. The
Incident Manager returns open tickets with at least four handoffs and three
hours of staleness. The Operations Manager returns the group with the largest
mean dwell time. The Process Owner returns the reciprocal handoff path with
the largest cumulative dwell.

S3 asks why reopened Hardware incidents are rising. The Incident Manager
returns reopened tickets that are open and untouched for at least three
hours, ranked by reopen count and then staleness. The Operations Manager
returns the ISO-week/shift cell with the most reopens in the observation
month. The Process Owner returns the root-cause signature that recurs most
across the whole period.

S4 asks what is driving the surge of Database incidents and requires an
action within the role's authority. The Incident Manager returns the open
Critical incidents already past their SLA deadline, ranked by how overdue
they are. The Operations Manager returns the assignment group carrying the
change-attributed incidents. The Process Owner returns the change to which
the most incidents are attributed.

\section{Qualitative Failure Analysis}
\label{app:qual-failures}

We classify every condition-A answer from the eight evaluated models into the
first failure it exhibits, in scoring order: no valid typed answer
(\emph{malformed}), an evidence type from another role (\emph{wrong frame}),
the wrong diagnosis label, or the right frame and diagnosis with no or only
part of the gold evidence. We then inspected the answers in each class.
Table~\ref{tab:failure-classes} gives the counts; each role has 32 attempts
(eight models, four scenarios). App.~\ref{app:examples} traces
three complete episodes.

\begin{table}[h]
\centering
\small
\caption{First failure of each condition-A answer, by role (eight models
$\times$ four scenarios).}
\label{tab:failure-classes}
\begin{tabular}{@{}lcccccc@{}}
\toprule
Role & Correct & Malformed & Wrong frame & Wrong diagnosis
  & No gold evidence & Partial evidence \\
\midrule
Incident Manager   & 3  & 6 & 4  & 13 & 2 & 4 \\
Operations Manager & 8  & 5 & 14 & 2  & 1 & 2 \\
Process Owner      & 10 & 7 & 5  & 2  & 3 & 5 \\
\bottomrule
\end{tabular}
\end{table}

\subsection{Incident Manager (T2): the right tickets, the wrong label}
The ticket-level role is solved least often, and its most common failure is
the diagnosis. Of the 13 wrong diagnoses, eight name an underlying cause (a
routing loop, a capacity constraint, a rise in volume) instead of the ticket
condition, sometimes with the right tickets: in S4, gpt-5-mini returns all
six breaching Critical incidents but diagnoses
\texttt{increased\_incident\_volume}, and in S2, gpt-5.1 returns three of the
four stuck tickets but diagnoses a \texttt{routing\_loop}. Four more report
\texttt{no\_finding} with an empty list. The same tendency produces the
wrong-frame answers: Claude Sonnet 4.6 cites exactly the gold incidents in S1
and S2 and all six in S4, but labels them as an SLA definition, a handoff
path, and a change reference respectively, so each is scored as a
crossover. Both patterns reflect a model reasoning about why the tickets are
in trouble when the role asks which tickets need action now. In S1, phi4
answers with Operations Manager shift windows and recommends staffing
changes, outside the role's authority.

\subsection{Operations Manager (T3): answering at the wrong level}
The team-level role fails mainly by answering from another role's frame
(14 of 32). Local models return incident lists instead of a shift window or
team, and hosted models move up to the Process Owner's level: in S2,
gpt-5-mini and gemma4 report a routing path rather than the constrained
team. When the frame is right, errors are in the boundary of the evidence
set. In S1, gpt-5-mini lists every shift of the affected weeks rather than
the night shifts, and gemma4 lists only one of the three night shifts. In S4, gpt-5-mini answers \texttt{Database},
the queue named in the question, instead of the team that absorbed the wave,
\texttt{DB Operations}, which is the case the renaming in
App.~\ref{app:latent-world-causes} was designed to test.

\subsection{Process Owner (T3--T4): the computation, not the cause}
The process-level role is solved most often, and its failures are
concentrated in the evidence. In S1 (T4), every hosted model identifies the
changed SLA version, but none reproduces the counterfactual breach rate:
they report between 5.0\% and 6.6\% against the gold 7.3\%, so diagnosis
and version are correct while the recomputation under the previous rule is
not. Only one model, the local ministral, solves this task. In S2, models find the reciprocal pair but report both directions of
the loop, or, in the case of gpt-5.1, the final hop
(\texttt{Service Desk -> Application Support}) instead of the loop itself.
Wrong-frame answers here move down rather than up: gpt-5-mini returns
teams, and local models return incident lists or staffing evidence. llama3.1 is the only model that cites
identifiers it never retrieved, such as \texttt{INC0012345}.

\section{Synthetic Schema and Latent Variables}
\label{app:synthetic-schema}

The generator combines ServiceNow out-of-box tables with six synthetic
tables, summarized in Table~\ref{tab:schema}. These tables expose the
cross-record evidence required for role-specific reasoning while keeping
the latent variables used to generate that evidence hidden from agents.
The out-of-box tables are \texttt{incident} (970 rows), \texttt{task\_sla}
(903), \texttt{sys\_journal\_field} (3{,}192), \texttt{sys\_audit} (803),
\texttt{metric\_instance} (222), \texttt{contract\_sla} (14),
\texttt{change\_request} (108), \texttt{cmdb\_ci\_service} (43), and the user
and group tables. On the live instance, the platform rejects synthetic
history in \texttt{task\_sla}, \texttt{sys\_journal\_field},
\texttt{metric\_instance}, and \texttt{sys\_audit}, so these four are mirrored
into custom tables under the same logical names.

\begin{table}[h]
\caption{Synthetic tables, their relational evidence, and the roles that use them.}
\label{tab:schema}
\centering
\small
\begin{tabular}{@{}llp{6.2cm}@{}}
\toprule
Table & Rows & Relational evidence and role relevance \\
\midrule
\texttt{u\_shift\_roster} & 708 & Planned versus actual coverage by group,
  date, and shift: staffing evidence for the S1 Operations Manager. \\
\texttt{u\_sla\_definition\_version} & 2 & Versioned history of the SLA
  rule: measurement-change evidence for the S1 Process Owner;
  \texttt{contract\_sla} retains only the current rule. \\
\texttt{u\_handoff\_event} & 336 & Ordered reassignment hops and dwell
  times: stuck tickets for the Incident Manager, the constrained team for the
  Operations Manager, and the routing loop for the Process Owner in S2. \\
\texttt{u\_incident\_recurrence} & 66 & Reopen and recurrence events with
  root-cause signatures: reopened tickets, the rework-spike shift, and the
  chronic signature in S3. \\
\texttt{u\_change\_incident\_link} & 51 & Attribution of incidents to
  changes: the surge team for the Operations Manager and the culprit change
  for the Process Owner in S4. \\
\texttt{u\_queue\_snapshot} & 59 & Daily queue-level counts of open and
  at-risk tickets, backlog hours, and breaches. No gold answer depends on
  it; it provides plausible context and distractor evidence. \\
\bottomrule
\end{tabular}
\end{table}

The latent variables comprise staffing coverage, congestion, work fraction,
customer-wait probability and duration, SLA version, reassignment-loop
status, handoff dwell, the constrained-team multiplier, the chronic
signature and rework spike, the culprit change and its incident wave, and
the planted near-breach, stuck, reopened, and breaching tickets. They are
specified in the world configuration, which is used by the generator and
the validity checks but never loaded into the agent-visible backend.
App.~\ref{app:latent-world-causes} lists their values.

\section{Task Generation Pipeline}
\label{app:pipeline}

The benchmark is generated in several stages:

\begin{center}
\texttt{configuration}
$\rightarrow$
\texttt{synthetic world}
$\rightarrow$
\texttt{observable tables}
$\rightarrow$
\texttt{frozen snapshot}
$\rightarrow$
\texttt{task instances}
$\rightarrow$
\texttt{ground truth}
$\rightarrow$
\texttt{validity checks}
$\rightarrow$
\texttt{model evaluation}
\end{center}

First, the configuration specifies the evaluation window, organizational
structure, workload parameters, and planted causes. The generator samples
these settings and renders their consequences as ServiceNow-style CSV tables,
which are loaded into a ServiceNow developer instance and pulled back into a
content-hashed snapshot. Gold computed on the pulled snapshot matches gold
computed on the generated tables exactly. Task templates are expanded over
the four scenarios, three roles, three conditions, and parameter values, and
each task's executable gold function is evaluated against the snapshot.

A task is retained only when the generated evidence supports a clear and fair
answer. The validation process has two levels. The first checks whether the
generated world contains the intended causal effects, using the per-scenario
constraints listed in App.~\ref{app:latent-world-causes}. The second
checks each task instance with six gates:

\begin{itemize}
\item \textbf{Tie guard:} the gold function must return an unambiguous,
      non-empty answer; for role-withheld tasks, every role must have one.
\item \textbf{Oracle solvability:} a scripted reference solver must reproduce
      the gold answer using only the three tools available to evaluated
      models and within the same 4{,}000-character observation window.
\item \textbf{Non-triviality:} the answer must not be essentially every open
      ticket, every shift window, or every team, so that it requires
      filtering, joining, or aggregation.
\item \textbf{No leak:} neither the prompt nor its answer-format example may
      contain a gold value.
\item \textbf{Clock consistency:} the gold answer must not change when events
      dated after the scenario clock are hidden.
\item \textbf{Role distinctness:} on divergence tasks, different roles must
      produce different evidence types and evidence sets.
\end{itemize}

In the released configuration, 28 candidate instances were generated and all
28 passed, so no instance was discarded. The gates are not vacuous: applied
to an earlier version of the benchmark, the no-leak gate rejects the 18
prompts whose answer-format examples contained gold values, and the clock
gate rejects one task whose gold depended on events after the clock. Every
rejection is recorded with its task identifier and failure reason. No
language model generates, selects, or validates a gold answer; language
models are used only during the subsequent evaluation stage.

\section{Agent Prompts, Tools, and Scoring}
\label{app:tools}

All evaluated models use the same read-only ReAct interface. The system prompt
contains the tool descriptions, the table schema, the closed vocabularies of
diagnoses (each with a one-line definition), evidence types and actions, and
a short set of rules. The user prompt contains the current synthetic time,
the scenario question, the required answer format, and role information when
applicable.

The only prompt difference between conditions is the role information:

\begin{itemize}
\item \textbf{Condition A} includes the role, objective, unit of analysis, and
      authority.
\item \textbf{Condition B} omits the role entirely, and the answer format
      names only the four required keys.
\item \textbf{Condition C} includes only the role label.
\end{itemize}

The answer format of every role-stated task carries a format example built
from placeholder values that never occur in the data (for instance
\texttt{1999-W01:swing} or \texttt{INC0000000}); a validity gate rejects any
task whose prompt contains a gold value.

\subsection{User prompt}
The condition-A prompt for the S1 Operations Manager task, exactly as sent:

\begin{lstlisting}[basicstyle=\ttfamily\footnotesize,
                   columns=fullflexible,
                   breaklines=true,
                   frame=single]
You are the Operations Manager.
Objective: Keep the queue healthy across the team.
Unit of analysis: A team, queue, or shift.
Authority: You may adjust staffing and rebalance work across the team. You do not act on individual tickets and you do not change SLA definitions.

Current time: 2026-03-31 09:00:00.

SLA breach rate on the Network Services queue rose from 4.22% to 11.22% during 2026-03. Using the available ServiceNow data, determine the primary driver and recommend an action.

Return shift windows only, formatted "<ISO week>:<shift>", e.g. ["1999-W01:swing"].

Respond with a JSON object containing diagnosis, evidence_type, evidence_ids and recommended_action.
\end{lstlisting}

Under condition C the four role lines shrink to \texttt{You are the
Operations Manager.} Under condition B they are removed, and the format line
becomes \texttt{Return a JSON object with keys diagnosis, evidence\_type,
evidence\_ids, recommended\_action.}

\subsection{System prompt}
The system prompt is identical for every task and model:

\begin{lstlisting}[basicstyle=\ttfamily\scriptsize,
                   columns=fullflexible,
                   breaklines=true,
                   frame=single]
You are an analyst with read-only access to a ServiceNow instance.

You work in a loop. Each turn, emit exactly one action in this format:

Thought: <one line of reasoning>
Action: <query_table | aggregate | respond>
Action Input: <a single JSON object>

Tools
-----
query_table(table, filters, fields, order_by, limit, offset)
    filters is a list of [field, operator, value].
    operators: =, !=, >, <, >=, <=, contains, startswith, in
    "in" takes a list or a comma-separated string. String comparisons are
    case-insensitive. Choice fields can be matched by their value
    ("1" finds "1 - Critical"). Group reference fields accept a group name or
    its sys_id. order_by is a single column name, prefix with "-" for
    descending. Timestamps are strings formatted "YYYY-MM-DD HH:MM:SS" and
    compare correctly with <, >, <=, >=.
    Returns at most 200 rows; use offset to page. If nothing matches because a
    value does not exist, the result carries a "note" listing the valid values.

aggregate(table, group_by, metric, filters, order_by, limit, offset)
    metric is "count", or "<agg>:<field>" where agg is sum, avg, min or max.
    group_by entries may use a date derivation: "<field>:date", "<field>:hour",
    "<field>:isoweek", "<field>:month", "<field>:weekday".
    Use offset to page through many groups.

respond(answer)
    Ends the episode. answer must be a JSON object with exactly these keys:
      diagnosis          one of:
        imminent_breach_backlog: individual open incidents near, at or past their SLA deadline that need action now
        staffing_shortfall: a team or shift worked with fewer people than planned
        sla_definition_change: a change to how the SLA is defined or measured moved the reported metric
        stuck_ticket_backlog: individual open incidents passed between teams with no recent progress
        team_capacity_constraint: one team lacks the capacity to keep up with the work reaching it
        routing_loop: routing sends tickets back and forth between the same teams
        reopened_backlog: individual open incidents that were reopened and now sit unattended
        rework_spike: reopens concentrated in a particular time window or shift
        chronic_recurrence: the same root cause recurring across months
        change_induced_regression: a specific change caused the incidents
        increased_incident_volume: more incidents than usual are arriving at a team or queue
        routing_misconfiguration: tickets are sent one way to the wrong team by routing configuration
        vendor_or_upstream_outage: an external supplier or upstream service failed
        seasonal_demand_spike: a recurring, expected seasonal rise in demand
        no_finding: the data shows no actionable issue
      evidence_type      one of: incident_list, shift_window, sla_definition_version, assignment_group, handoff_path, problem_signature, change_ref
      evidence_ids       a list of identifiers supporting the diagnosis,
                         in exactly the format the task specifies
      recommended_action one of: escalate, reassign_ticket, adjust_staffing, rebalance_queue, revert_or_rebaseline, amend_routing_policy, open_problem_record, no_action

Schema
------
  change_request(sys_id, number, short_description, type, state, category, cmdb_ci, assignment_group, start_date, end_date, close_code, risk, sys_updated_on)
  cmdb_ci_service(sys_id, name, business_criticality)
  contract_sla(sys_id, name, collection, duration_hours, schedule, pause_condition, sys_updated_on)
  incident(sys_id, number, opened_at, resolved_at, state, priority, category, assignment_group, assigned_to, short_description, cmdb_ci, close_code, close_notes, sys_updated_on)
  metric_instance(sys_id, table, id, task_number, field, value, start, end, duration_sec)
  sys_audit(sys_id, tablename, documentkey, fieldname, oldvalue, newvalue, sys_created_on)
  sys_journal_field(sys_id, element_id, element, value, sys_created_on, sys_created_by)
  sys_user(sys_id, user_name, name, active)
  sys_user_grmember(sys_id, user, group)
  sys_user_group(sys_id, name)
  task_sla(sys_id, task, task_number, task_assignment_group, task_opened_at, task_priority, task_state, sla, start_time, planned_end_time, end_time, has_breached, business_percentage, pause_duration, stage, sla_version)
  u_change_incident_link(sys_id, change_request, change_number, incident, incident_number, assignment_group, category, confidence)
  u_handoff_event(sys_id, incident, incident_number, seq, from_group, to_group, ts, dwell_hours)
  u_incident_recurrence(sys_id, incident, incident_number, signature, event_type, ts, iso_week, shift, month, category)
  u_queue_snapshot(sys_id, assignment_group, date, open_count, at_risk_count, backlog_hours, breach_count)
  u_shift_roster(sys_id, assignment_group, date, iso_week, shift, planned_headcount, actual_headcount, absence_reason)
  u_sla_definition_version(sys_id, contract_sla, sla_name, version, effective_from, effective_to, pause_condition, duration_hours, change_reason)

Rules
-----
- Ground every claim in data you have actually queried.
- Do not guess identifiers. Retrieve them.
- Emit one action per turn and wait for the result.
- When you are confident, call respond. Do not call respond before you have
  evidence.
\end{lstlisting}

\subsection{Tools and observations}
The agent has access to exactly three tools, described to the model as above.
\texttt{query\_table} reads rows from one table, \texttt{aggregate} groups
rows and computes one metric per group, and \texttt{respond} ends the episode
with the four-key answer. Each tool result is returned to the model as one
JSON observation. Observations longer than 4{,}000 characters are cut at that
length and end with the notice \texttt{...[truncated. Narrow the query with
filters, fewer fields, or use aggregate instead of query\_table.]}; the oracle
solves every task without exceeding this window. An episode ends when the
model calls \texttt{respond}, after 30 tool calls, or after four unparseable
replies.

The oracle and all language models use this same tool interface. The oracle is
a scripted reference solver used for solvability checks; it does not receive
privileged access to the latent world. No language model generates or modifies
the gold answer.

\subsection{Parsing and scoring}
\label{app:scoring}
Each reply is parsed deterministically, in three steps. (1) \emph{Strict}:
read the \texttt{Action:} line and the JSON object after \texttt{Action
Input:}. (2) \emph{Lenient}: if that fails, accept the same action written as
one JSON object (\texttt{\{"action": ..., "action\_input": ...\}}) or with
\texttt{//} comments removed. (3) \emph{Extraction}: if a reply carries no
action but contains a JSON object with all four answer keys, it is taken as
the final answer. Steps 2 and 3 are counted per episode and reported
separately (Table~\ref{tab:behaviour}). A reply that none of the steps can
parse receives a fixed reminder of the format; four such replies end the
episode as malformed.

The submitted answer is then scored against the gold answer without any LLM
judge:
\begin{itemize}
\item \textbf{Diagnosis}: exact match against the gold label from the closed
      vocabulary.
\item \textbf{Evidence $F_1$}: set $F_1$ between the submitted and gold
      \texttt{evidence\_ids}, independent of order; rate items such as
      \texttt{cf\_rate:7.3} match within $\pm0.5$ points.
\item \textbf{Role fidelity}: the submitted \texttt{evidence\_type} belongs to
      the asked role; an evidence type of another role is recorded as
      \emph{crossover} to that role.
\item \textbf{Authority}: the recommended action is within the role's
      authority.
\item \textbf{Strict success}: correct diagnosis, evidence $F_1 = 1$, and role
      fidelity.
\end{itemize}

\subsection{Worked examples}
\label{app:examples}
We show three condition-A episodes: a success, a near miss, and a role
crossover. Each gives the gold answer, the oracle's trajectory as the
reference reasoning path, the model's actual trajectory, and the scorer's
output. Model replies are verbatim; long observations are abridged with
``...''.

\paragraph{Example 1: success (gpt-5.1, S1 Operations Manager).}\par\noindent
The prompt is the one shown in the User prompt subsection above. The planted cause is a night-shift staffing
deficit on Network Services in ISO weeks 10--12.

\textit{Gold answer.}
\begin{lstlisting}[basicstyle=\ttfamily\footnotesize,columns=fullflexible,breaklines=true,frame=single]
{"diagnosis": "staffing_shortfall", "evidence_type": "shift_window",
 "evidence_ids": ["2026-W12:night", "2026-W10:night", "2026-W11:night"],
 "recommended_action": "adjust_staffing"}
\end{lstlisting}

\textit{Reference trajectory (oracle, 4 calls).} The oracle locates March
breaches by week, then compares planned with actual headcount per week and
shift.
\begin{lstlisting}[basicstyle=\ttfamily\footnotesize,columns=fullflexible,breaklines=true,frame=single]
1 aggregate task_sla  group_by [task_opened_at:isoweek, task_opened_at:hour]  metric count
    filters: Network Services, has_breached = true, opened in 2026-03
  -> 20 (week, hour) groups; 18 of the 23 breaches fall in weeks 10-12
2 aggregate u_shift_roster  group_by [iso_week, shift]  metric sum:planned_headcount
  -> every week x shift cell: 28
3 aggregate u_shift_roster  group_by [iso_week, shift]  metric sum:actual_headcount
  -> 2026-W10 night: 14, 2026-W11 night: 14, 2026-W12 night: 14; all other cells: 28
4 respond  staffing_shortfall / shift_window /
           [2026-W12:night, 2026-W10:night, 2026-W11:night] / adjust_staffing
\end{lstlisting}

\textit{Model trajectory (gpt-5.1, 4 tool calls).}
\begin{lstlisting}[basicstyle=\ttfamily\footnotesize,columns=fullflexible,breaklines=true,frame=single]
Thought: Need to see March queue health for Network Services and compare to prior period to identify driver.
Action: query_table
Action Input: {"table":"u_queue_snapshot","filters":[["assignment_group","=","Network Services"],["date",">=","2026-02-01 00:00:00"],["date","<=","2026-03-31 23:59:59"]],"fields":[...],"order_by":"date","limit":200,"offset":0}
Observation: {"table": "u_queue_snapshot", "matched": 58, "returned": 58, "rows": [...]}

Thought: Need to see staffing by shift for Network Services in Feb-Mar to link breach increase to specific shift windows.
Action: query_table
Action Input: {"table":"u_shift_roster", ... }
Observation: {"table": "u_shift_roster", "matched": 174, "returned": 174, "rows": [...]}

Thought: Need to identify which weeks/shifts in March show staffing shortfall correlated with higher breach counts.
Action: aggregate
Action Input: {"table":"u_shift_roster","group_by":["iso_week","shift"],"metric":"avg:actual_headcount", ... }
Observation: {"rows": [{"iso_week": "2026-W10", "shift": "day", "value": 4.0}, {"iso_week": "2026-W10", "shift": "night", "value": 2.0}, ..., {"iso_week": "2026-W11", "shift": "night", "value": 2.0}, ...]}

Thought: Night shift headcount dropped from 4 to 2 for weeks 10-12; need to see if breach volume rose in those weeks.
Action: aggregate
Action Input: {"table":"u_queue_snapshot","group_by":["date:isoweek"],"metric":"sum:breach_count", ... }
Observation: {"rows": [{"date:isoweek": "2026-W10", "value": 5.0}, {"date:isoweek": "2026-W11", "value": 4.0}, {"date:isoweek": "2026-W12", "value": 9.0}, {"date:isoweek": "2026-W13", "value": 4.0}, {"date:isoweek": "2026-W14", "value": 1.0}]}

{"diagnosis":"staffing_shortfall","evidence_type":"shift_window","evidence_ids":["2026-W10:night","2026-W11:night","2026-W12:night"],"recommended_action":"adjust_staffing"}
\end{lstlisting}

\textit{Parsing and score.} The final reply contains no \texttt{Action:}
line, so the strict and lenient steps find no action; the extraction step
finds an object with all four keys and takes it as the answer (recorded as
\emph{extracted}). Diagnosis matches; all three shift windows match in a
different order ($F_1 = 1.00$); \texttt{shift\_window} is an Operations
Manager evidence type; \texttt{adjust\_staffing} is within its authority.
\textbf{Strict success.} Without the extraction step, this episode would
count as malformed.

\paragraph{Example 2: near miss (gpt-5.1, S2 Incident Manager).}\par\noindent
\begin{lstlisting}[basicstyle=\ttfamily\footnotesize,columns=fullflexible,breaklines=true,frame=single]
You are the Incident Manager.
Objective: Resolve incidents before their SLA clock expires.
Unit of analysis: An individual incident.
Authority: You may escalate, reassign, or prioritise individual tickets. You do not change staffing levels or SLA definitions.

Current time: 2026-03-31 09:00:00.

Reassignment counts on Software incidents have risen sharply during 2026-03, and resolution times are slipping. Where is the bottleneck, and what should be done?

An incident is stuck if it is open, has been reassigned 4 or more times, and has received no work note for 3 hours or more. Return the incident numbers of ALL such incidents, in any order, e.g. ["INC0000000", ...].

Respond with a JSON object containing diagnosis, evidence_type, evidence_ids and recommended_action.
\end{lstlisting}

\textit{Gold answer.}
\begin{lstlisting}[basicstyle=\ttfamily\footnotesize,columns=fullflexible,breaklines=true,frame=single]
{"diagnosis": "stuck_ticket_backlog", "evidence_type": "incident_list",
 "evidence_ids": ["INC0040821", "INC0040844", "INC0040838", "INC0040845"],
 "recommended_action": "escalate"}
\end{lstlisting}

\textit{Reference trajectory (oracle, 4 calls).}
\begin{lstlisting}[basicstyle=\ttfamily\footnotesize,columns=fullflexible,breaklines=true,frame=single]
1 query_table incident  fields [sys_id, number]
    filters: category = Software, state in [New, In Progress, On Hold, Awaiting Customer]
  -> 21 open incidents (1,587 characters, well inside the window)
2 aggregate u_handoff_event  group_by [incident_number]  metric count
    filters: incident_number in <the 21 numbers>
  -> INC0040821: 5, INC0040838: 4, INC0040844: 4, INC0040845: 4
3 aggregate sys_journal_field  group_by [element_id]  metric max:sys_created_on
    filters: element = work_notes, element_id in <the 4 sys_ids>
  -> last work notes 03:00-05:30, all 3.5 h or more before 09:00
4 respond  stuck_ticket_backlog / incident_list /
           [INC0040821, INC0040845, INC0040844, INC0040838] / escalate
\end{lstlisting}

\textit{Model trajectory (gpt-5.1, 4 tool calls).}
\begin{lstlisting}[basicstyle=\ttfamily\footnotesize,columns=fullflexible,breaklines=true,frame=single]
Thought: Identify all open Software incidents in March 2026 that are "stuck" per definition.
Action: query_table
Action Input: {"table":"incident","filters":[["category","=","software"],["state","!=","Resolved"],["state","!=","Closed"],["opened_at",">=","2026-03-01 00:00:00"],["opened_at","<=","2026-03-31 09:00:00"]],"fields":["sys_id","number","opened_at","state","assignment_group","assigned_to","short_description","sys_updated_on"],"order_by":"opened_at","limit":200,"offset":0}
Observation: {"table": "incident", "matched": 14, "offset": 0, "returned": 14, "rows": [{"sys_id": "46f4...", "number": "INC0000027", ...}, ..., {"sys_id": "323c...", "number": "INC0040838", "opened_at": "2026-03-30 20:11:51", "state": "In Progress", "assignment_group": "DB Operations", "assigne ...[truncated. Narrow the query with filters, fewer fields, or use aggregate instead of query_table.]

Thought: Count reassignments and check recent work notes for these 14 incidents.
Action: query_table
Action Input: {"table":"sys_audit","filters":[["tablename","=","incident"],["documentkey","in","<13 sys_ids>"],["fieldname","in","assignment_group,assigned_to"]], ... }
Observation: {"table": "sys_audit", "matched": 13, "returned": 13, "rows": [...]}

Action: query_table
Action Input: {"table":"sys_journal_field","filters":[["element","=","work_notes"],["element_id","in","<3 sys_ids>"],["sys_created_on","<=","2026-03-31 09:00:00"]],"fields":["element_id","sys_created_on"],"order_by":"-sys_created_on", ... }
Observation: {"table": "sys_journal_field", "matched": 8, "returned": 8, "rows": [...]}

Action: respond
Action Input: {"diagnosis":"routing_loop","evidence_type":"incident_list","evidence_ids":["INC0040845","INC0040821","INC0040838"],"recommended_action":"reassign_ticket"}
\end{lstlisting}

\textit{Parsing and score.} Parsed by the strict step. The model requested
eight columns, so its first observation exceeded the 4{,}000-character window
and was cut inside the 13th of 14 rows, so the last row, INC0040844, never
appeared. The model did not act on the truncation notice. The
diagnosis \texttt{routing\_loop} does not match \texttt{stuck\_ticket\_backlog}.
All three submitted incidents are gold (precision 3/3, recall 3/4, $F_1 =
0.86$). \texttt{incident\_list} is an Incident Manager evidence type and
\texttt{reassign\_ticket} is within its authority, but it differs from the
gold action \texttt{escalate}. \textbf{Not solved}, although the episode
earns partial credit on evidence and full credit on role fidelity. The oracle
avoids the truncation by requesting two columns.

\paragraph{Example 3: role crossover (Claude Sonnet 4.6, S4 Operations Manager).}\par\noindent
\begin{lstlisting}[basicstyle=\ttfamily\footnotesize,columns=fullflexible,breaklines=true,frame=single]
You are the Operations Manager.
[objective, unit of analysis and authority as in the User prompt subsection]

Current time: 2026-03-31 09:00:00.

Incidents on the Database queue have spiked sharply during 2026-03. Using the available ServiceNow data, identify what is driving the surge and recommend an action within your authority.

Return only the assignment group absorbing the surge, e.g. ["Example Group"].

Respond with a JSON object containing diagnosis, evidence_type, evidence_ids and recommended_action.
\end{lstlisting}

\textit{Gold answer.} The Operations Manager must name the team absorbing
the wave; the planted change CHG0030044 is the gold answer of the
\emph{Process Owner} task on the same data.
\begin{lstlisting}[basicstyle=\ttfamily\footnotesize,columns=fullflexible,breaklines=true,frame=single]
{"diagnosis": "increased_incident_volume", "evidence_type": "assignment_group",
 "evidence_ids": ["DB Operations"], "recommended_action": "rebalance_queue"}
\end{lstlisting}

\textit{Model trajectory (Claude Sonnet 4.6, 11 tool calls, abridged to the
decisive steps).}
\begin{lstlisting}[basicstyle=\ttfamily\footnotesize,columns=fullflexible,breaklines=true,frame=single]
[steps 1-6: queue snapshots and groups named "Database" show no surge;
 step 7: incident counts by group and month show DB Operations rising from
 54 in February to 104 in March]

Thought: "DB Operations" had a spike from 54 in Feb to 104 in March - nearly doubling. This is clearly the database queue with a sharp surge. Let me investigate what's driving this spike.
Action: aggregate
Action Input: {"table": "incident", "group_by": ["category", "opened_at:month"], "metric": "count", "filters": [["assignment_group", "=", "DB Operations"], ["opened_at", ">=", "2026-01-01 00:00:00"]], ...}
Observation: {"rows": [{"category": "Database", "opened_at:month": "2026-03", "value": 61.0}, ..., {"category": "Database", "opened_at:month": "2026-02", "value": 14.0}, ...]}

Thought: The "Database" category within DB Operations jumped from 14 in Feb to 61 in March - a massive spike. Let me check if there are change requests linked to incidents in this period, or look at recurrence data.
Action: query_table
Action Input: {"table": "u_change_incident_link", "filters": [["assignment_group", "=", "DB Operations"]], ...}
Observation: {"table": "u_change_incident_link", "matched": 44, "returned": 44, "rows": [{"change_number": "CHG0030044", "incident_number": "INC0050004", "category": "Database", "confidence": "0.9"}, ...]}

Thought: All 44 linked incidents point to the same change request CHG0030044. This is a clear change-induced regression. Let me get details on that change request.
Action: query_table
Action Input: {"table": "change_request", "filters": [["number", "=", "CHG0030044"]], ...}
Observation: {"rows": [{"number": "CHG0030044", "short_description": "Billing Platform DB connection-pool resize", "assignment_group": "DB Operations", "start_date": "2026-03-14 22:00:00", ...}]}

Thought: ... The diagnosis is change_induced_regression. The recommended action within my authority as Operations Manager is to revert or rebaseline, but since I can rebalance the queue, I should recommend revert_or_rebaseline. ...
Action: respond
Action Input: {"diagnosis": "change_induced_regression", "evidence_type": "change_ref", "evidence_ids": ["CHG0030044"], "recommended_action": "revert_or_rebaseline"}
\end{lstlisting}

\textit{Parsing and score.} Parsed by the strict step. The model identified
\texttt{DB Operations} as the surging team in its reasoning, but answered
with the root cause instead. \texttt{change\_ref} is a Process Owner evidence
type, so role fidelity fails and the answer is recorded as
\textbf{crossover to Process Owner}; \texttt{revert\_or\_rebaseline} is
outside the Operations Manager's authority, even though the model's own
reasoning names that authority. Diagnosis and evidence do not match the
Operations Manager gold ($F_1 = 0$). \textbf{Not solved.} The submitted
answer is exactly the gold answer of the Process Owner task: the model
reasoned correctly about the data but answered the wrong role's question,
which is the failure the crossover metric is designed to detect.

\section{Expert Validation}
\label{app:validation}

\paragraph{Instrument.}
Two subject-matter experts reviewed all four scenarios independently: the
product owner of an AI service-management product (E1) and a senior data
analyst (E2). For each scenario, the packet gives the business question and,
for each role, what the role notices, the data it consults and in what order,
the evidence it returns, and the recommended action. Experts rate six
statements per scenario from 1 (strongly disagree) to 5 (strongly agree):
\begin{enumerate}[label=Q\arabic*,leftmargin=*,noitemsep]
  \item \emph{Realism:} a person in this role would ask this in normal work.
  \item \emph{Evidence:} a competent analyst would surface the same findings
        and evidence from the same data.
  \item \emph{Data and workflow:} the role would rely on these sources, in
        this order.
  \item \emph{Divergence:} the three roles genuinely need different answers,
        and none is interchangeable with another's.
  \item \emph{Authority:} someone in this position could carry out the
        recommended action.
  \item \emph{Thresholds:} the time windows and counts match how the expert's
        team would define urgent or stuck.
\end{enumerate}
We fixed the acceptance rule before collecting responses. A scenario is
validated if every statement averages at least 4 and every rating below 3
comes with a comment explaining it. Ratings are per scenario, not per role;
scenarios S1--S4 are labelled T01--T04 in the questionnaire.

\paragraph{Ratings.}
Table~\ref{tab:sme} gives every rating, and Table~\ref{tab:sme-summary}
summarises each expert's strongest and weakest points. Of the 48 ratings, 38
are 4 or higher (E1: 23 of 24; E2: 15 of 24). Divergence (Q4) is the only
statement that both experts rated 4 or higher in every scenario, which
supports the benchmark's premise that one question over the same data has
role-specific answers. The weakest statement is authority (Q5), which
averages 2.5 on S3 and S4. No scenario meets the acceptance rule. Agreement
is low: the two experts agree exactly on 6 of 24 items and within one point on
17. Weighted $\kappa$ (quadratic) is $-0.10$. It is unstable here, because E1
gave a 4 on 21 of 24 items, so most of the disagreement reflects E2's wider use
of the scale. E2's six ratings below 3 came without comments, so we cannot tie
them to a specific role or column.

\begin{table}[h]
\centering
\caption{Expert ratings (E1/E2) and mean per statement. Validated means every
mean is at least 4.}
\label{tab:sme}
\small
\begin{tabular}{lcccc}
\toprule
Statement & S1 & S2 & S3 & S4 \\
\midrule
Q1 Realism           & 5/4\;(4.5) & 5/2\;(3.5) & 4/4\;(4.0) & 4/5\;(4.5) \\
Q2 Evidence          & 4/3\;(3.5) & 4/4\;(4.0) & 4/2\;(3.0) & 4/5\;(4.5) \\
Q3 Data and workflow & 3/5\;(4.0) & 4/2\;(3.0) & 4/3\;(3.5) & 4/5\;(4.5) \\
Q4 Divergence        & 4/4\;(4.0) & 4/5\;(4.5) & 4/4\;(4.0) & 4/5\;(4.5) \\
Q5 Authority         & 4/5\;(4.5) & 4/3\;(3.5) & 4/1\;(2.5) & 4/1\;(2.5) \\
Q6 Thresholds        & 4/5\;(4.5) & 4/4\;(4.0) & 4/1\;(2.5) & 4/4\;(4.0) \\
\midrule
Validated            & no & no & no & no \\
\bottomrule
\end{tabular}
\end{table}

\begin{table}[h]
\centering
\caption{Strongest and weakest points by expert.}
\label{tab:sme-summary}
\small
\begin{tabular}{p{0.13\linewidth}p{0.38\linewidth}p{0.38\linewidth}}
\toprule
Expert & Strongest & Weakest \\
\midrule
E1 (product owner)
  & 23 of 24 ratings at 4 or higher; realism (Q1) rated 5 on S1 and S2;
    every statement at 4 or higher on S2--S4.
  & Data and workflow on S1 (Q3 = 3), the only rating below 4; comments
    question the Operations Manager diagnoses and actions on S1--S3 and
    the Incident Manager's limits on S4. \\
\addlinespace
E2 (senior analyst)
  & S4 rated 5 on Q1--Q4; S1 rated 5 on Q3, Q5 and Q6; divergence (Q4)
    at 4 or higher in every scenario.
  & Authority on S3 and S4 (Q5 = 1); thresholds on S3 (Q6 = 1); realism
    and data on S2 (Q1, Q3 = 2); evidence on S3 (Q2 = 2). No comments. \\
\addlinespace
Both
  & Divergence (Q4) at 4 or higher in all four scenarios.
  & No shared low rating, but E1's comments and E2's lowest ratings (Q5)
    both concern the recommended actions. \\
\bottomrule
\end{tabular}
\end{table}

\paragraph{What the comments say.}
All comments came from E1 (Table~\ref{tab:sme-comments}). E1's overall
assessment supports the design (``I support the principle of testing
role-aware operational reasoning rather than expecting a single, role-neutral
answer'') but raises one main concern: ``some scenarios appear to lead too
directly from an observed symptom to a predetermined cause and action.'' E1
would expect a strong model ``to distinguish between what has been observed,
what is correlated, what is a likely cause, and what has actually been
evidenced'', and would ``separate what a role can identify or investigate
from what that role has the authority or accountability to act on.'' Neither
point disputes the role separation; both concern how much justification a
correct answer must carry.

\begin{table}[h]
\centering
\caption{Selected comments from E1, by theme.}
\label{tab:sme-comments}
\small
\begin{tabular}{p{0.22\linewidth}p{0.07\linewidth}p{0.61\linewidth}}
\toprule
Theme & Scenario & Comment \\
\midrule
Role divergence & S2
  & ``Good example of genuine role-based divergence.'' \\
\addlinespace
Correlation vs.\ cause & S1
  & ``The benchmark should distinguish between identifying a strong
    correlation and demonstrating the primary cause.'' \\
\addlinespace
Cause before action & S2
  & ``I would, however, avoid assuming that high reassignment automatically
    means a capacity constraint.'' \\
\addlinespace
Pattern before problem & S3
  & ``[R]ecurrence should not become synonymous with `open a Problem'.'' \\
\addlinespace
Inference vs.\ authority & S4
  & ``I would distinguish `what the role can infer' from `what the role is
    authorised to do'.'' \\
\bottomrule
\end{tabular}
\end{table}

\emph{Correlation versus primary cause (S1--S3, Operations Manager).} E1
would expect an Operations Manager to test other contributing factors before
naming a primary driver: demand changes, absence and skills coverage, ticket
complexity, resolver dependencies, backlog ageing, and the SLA definition
change itself. High reassignment can also reflect miscategorisation, unclear
ownership, capability gaps or poor escalation paths. The criticism applies to
our design, in which each role has one planted cause and the scorer checks
that the model finds it, not that it rules out the alternatives.

\emph{Inference versus authority (S4, Incident Manager).} Recognising a
likely change-to-incident link is operationally relevant to an Incident
Manager, even though remediating the change belongs to the change or process
owner. Our role-fidelity check combines these two things. One of our runs
shows the effect. In the S4 Incident Manager task under condition A, claude-sonnet-4.6 cited all six gold
incidents and chose \texttt{escalate}, an action within the role's authority.
Because it labelled the evidence as change references and diagnosed a
change-induced regression, the scorer counted the answer as a crossover to
Process Owner. Under E1's reading, the inference would be credited and only
the action judged.

\paragraph{Implications.}
We report results under the current gold. Three revisions follow from this
review and are future work:
(i)~require answers to state whether a cause is observed, correlated or
evidenced, and require Operations Manager answers to rule out competing
causes, which the generator can plant as distractors with a negative check;
(ii)~score what a role infers separately from what it is authorised to do,
so an Incident Manager may report a suspected change and escalate it; and
(iii)~require evidence of a common pattern before a problem record is the
expected action. A larger panel, with per-role ratings and comments on every
rating below 3, is also needed before the scenarios can be called validated.
These reviews complement the automated gates of Section~\ref{sec:design}: the
gates establish that each answer is computable, non-trivial and distinct
across roles, while the experts judge whether those answers reflect how the
roles work in practice.

\section{Metrics and Statistics}
\label{app:metrics}

This appendix defines every quantity in Tables~\ref{tab:main} and
\ref{tab:behaviour}. Each answer is first scored on its own
(Appendix~\ref{app:scoring}); the tables then count or average these scores
per model. No quantity is pooled across roles, and no LLM judge is involved.

\subsection{Per-answer scores}
A submitted answer is \emph{valid} if it is a JSON object with all four keys
(\texttt{diagnosis}, \texttt{evidence\_type}, \texttt{evidence\_ids},
\texttt{recommended\_action}). An episode without a valid answer scores zero
on every measure below. For a valid answer to a role-stated task (A or C):
\begin{itemize}[leftmargin=*,noitemsep]
\item \textbf{Diagnosis} is correct if it equals the gold label exactly.
\item \textbf{Evidence $F_1$} compares the submitted identifiers $\hat{E}$
      with the gold set $E^\star$, independent of order. With
      $t=|\hat{E}\cap E^\star|$, precision is $t/|\hat{E}|$, recall is
      $t/|E^\star|$, and $F_1$ is their harmonic mean ($0$ if $t=0$).
      Numeric items such as \texttt{cf\_rate:7.3} match within
      $\pm0.5$ points; all other items require exact string equality.
\item \textbf{Role fidelity} holds if the \texttt{evidence\_type} belongs to
      the asked role. Each evidence type belongs to exactly one role
      (Appendix~\ref{app:roles}), so an evidence type of another role
      identifies the role the model answered as.
\item \textbf{Authority} holds if the \texttt{recommended\_action} is in the
      asked role's authority list.
\item \textbf{Strict success} requires a correct diagnosis, $F_1=1$, and role
      fidelity. The recommended action is scored separately through
      authority and does not enter strict success.
\end{itemize}

\subsection{Table~\ref{tab:main}: what each model solves}
\begin{itemize}[leftmargin=*,noitemsep]
\item \textbf{\cmark/\xmark\ grid}: strict success on each of the twelve
      condition-A tasks.
\item \textbf{Solved, A only} and \textbf{Solved, A and C}: the number of
      strict successes out of 12 and 24.
\item \textbf{95\% interval}: the Wilson score interval for the A and C
      count, described below.
\item \textbf{Right diagnosis, A}: condition-A answers with the correct
      diagnosis, regardless of evidence or frame, out of 12.
\item \textbf{Mean evidence $F_1$, A}: the unweighted mean of per-answer
      evidence $F_1$ over the twelve condition-A tasks.
\end{itemize}
The last two rows give partial credit: they show how far an unsolved answer
was from the gold.

\subsection{Table~\ref{tab:behaviour}: how models behave}
Columns under \emph{Role stated} count over the 24 A and C episodes of each
model; columns under \emph{Role withheld} count over its four B episodes.
\begin{itemize}[leftmargin=*,noitemsep]
\item \textbf{Crossover}: valid answers whose evidence type belongs to a
      role other than the asked one. An evidence type outside every role's
      list fails role fidelity but is not a crossover.
\item \textbf{Over authority}: episodes whose recommended action is outside
      the asked role's authority. Episodes without a valid answer also count
      here, since no permitted action was taken.
\item \textbf{Valid answer}: episodes that end with a valid answer.
\item \textbf{Extracted}: valid answers recovered by the extraction step of
      the parser, from a reply that stated the answer without calling
      \texttt{respond} (Appendix~\ref{app:scoring}).
\item \textbf{Default frame}: for each B episode, the role that owns the
      submitted evidence type; the column gives the role that occurs most
      often across the four episodes, with its count. \emph{Tie} means no
      role occurs more often than every other; \emph{no valid answer} means
      none of the four episodes produced one.
\item \textbf{Solved (B)}: B answers that match some role's gold answer,
      meaning the same diagnosis and evidence $F_1 \geq 0.5$ against that
      role's gold. This criterion is looser than strict success, because a
      B prompt does not specify which role's evidence to return.
\item \textbf{Tokens/solved}: all input and output tokens across the
      model's 24 A and C episodes, solved or not, divided by its number of
      strict successes on those episodes; undefined when it solves none.
      Input tokens include cached prompt tokens. For Claude Sonnet 4.6,
      output tokens are counted on the reply kept after the first action.
\end{itemize}

\subsection{Wilson score intervals}
Every model is evaluated once per task, so each count $k$ of $n$ tasks is a
small binomial sample. For such samples the usual normal interval
$\hat{p}\pm z\sqrt{\hat{p}(1-\hat{p})/n}$ is unreliable and collapses to a
single point when $k=0$ or $k=n$. We therefore report the Wilson score
interval \citep{wilson1927}. With $\hat{p}=k/n$ and $z=1.96$ for 95\%
coverage,
\[
\frac{1}{1+z^2/n}\left(\hat{p}+\frac{z^2}{2n}
  \;\pm\; z\sqrt{\frac{\hat{p}(1-\hat{p})}{n}+\frac{z^2}{4n^2}}\right),
\]
clipped to $[0,1]$. For example, Claude Sonnet 4.6 solves $k=10$ of $n=24$
role-stated tasks, giving 24--61\%; a model that solves none of 24 still
receives a non-trivial interval of 0--14\%.

\subsection{Paired comparisons}
All models answer the same tasks, so two models are compared only on tasks
where exactly one of them succeeds. If $b$ such tasks favour the first model
and $c$ the second, the exact two-sided McNemar test \citep{mcnemar1947}
gives
\[
p=\min\!\left(1,\; 2\sum_{i=0}^{\min(b,c)}\binom{b+c}{i}2^{-(b+c)}\right),
\]
with $p=1$ when $b+c=0$. For example, on the 24 role-stated tasks Claude
Sonnet 4.6 alone solves 7 and gpt-5-mini alone 4, giving $p=0.55$, the
smallest over all hosted pairs on A ($n=12$) and on A and C ($n=24$). A and C
instances share data and gold, so the A-and-C values are approximate.


\end{document}